\documentclass[11pt,a4paper,logo,copyright,nonumbering]{baidu_report}
\usepackage[numbers,square,sort&compress]{natbib}
\usepackage{caption}
\usepackage{subcaption}
\usepackage{booktabs}
\usepackage{multirow}
\usepackage{hyperref}
\definecolor{citecolor}{HTML}{1976D2}
\hypersetup{colorlinks=true,linkcolor=black,urlcolor=cyan,citecolor=citecolor}
\renewcommand{\today}{}

\title{\centering
  \raisebox{-0.25\height}{%
    \includegraphics[width=1.2cm]{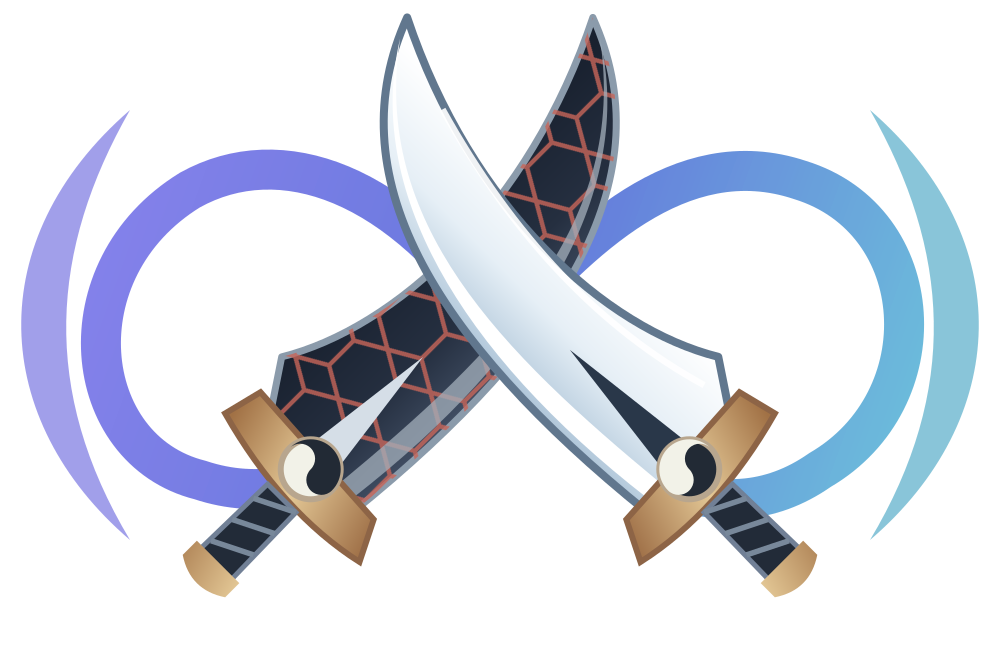}%
  }\hspace{0.5em}Unlimited SVG Works\\[3pt]
  {\large\normalfont\textit{%
    Trace On - Projection of Visual Worlds into SVG-Anything%
  }}
}

\newsavebox{\AuthorNames}
\DeclareRobustCommand{\AuthorBlock}{%
  {\normalfont\fontsize{11}{15}\selectfont
    \sbox{\AuthorNames}{\shortstack[c]{%
      Fanfan Liu, Youyang Yin, Mingxin Huang, Jinyue Chen, Xin Zhao,\\[1pt]
      Kangheng Lin, Yichen Zhang, Zefeng Zhang, Shuaiyi Nie, Zhenyu Zhang, YY
    }}%
    \usebox{\AuthorNames}%
    \llap{\raisebox{-15pt}[0pt][0pt]{%
      \makebox[\wd\AuthorNames][c]{\small\itshape Baidu ERNIE, Multimodal Team}%
    }}%
  }%
}
\author{\AuthorBlock}

\begin{abstract}
We introduce Unlimited SVG, a 3B Mixture-of-Experts (MoE) model with 0.5B active parameters that projects complex visual worlds into structured SVG representations. 
To achieve this, our approach delivers two core capabilities: fine-grained visual perception and explicit visual logic. 
Through fine-grained visual perception, Unlimited SVG accurately localizes visual elements even in crowded scenes, capturing shapes, colors, text, and fine lines across the canvas. 
Building on this perception, explicit visual logic organizes visual elements into interpretable graphical primitives and compositional layers, making their attributes and spatial relationships explicit. 
To develop these capabilities, we employ a quality-guided recursive improvement framework that combines rendering-based verification, positive–negative feedback learning, and reinforcement learning. We further introduce Unlimited SVG Bench\footnotemark, covering 500 images across 15 visual categories with 22,796 fine-grained evaluation questions. Unlimited SVG achieves an overall score of 68.6, outperforming Claude Opus 5.5 (46.6) and Qwen4 Max (45.8) and ranking behind only GPT-6.2 Astra (77.7) and Gemini 4 Carbon (76.4). 
The project page                                                                                                                                                                                                                                                                                                                                                                                                                                                                                                                                                                                                                                                                                                                                                                                                                                                                                                                                                                                                                                                                                                                is available at~\url{https://unlimited-svg.github.io}.
\end{abstract}

\begin{document}
\pagestyle{fancy}
\maketitle
\footnotetext{\url{https://github.com/ernie-research/Unlimited-SVG-Bench}}
\begin{figure*}[!h]
  \centering
  \includegraphics[width=0.75\linewidth]{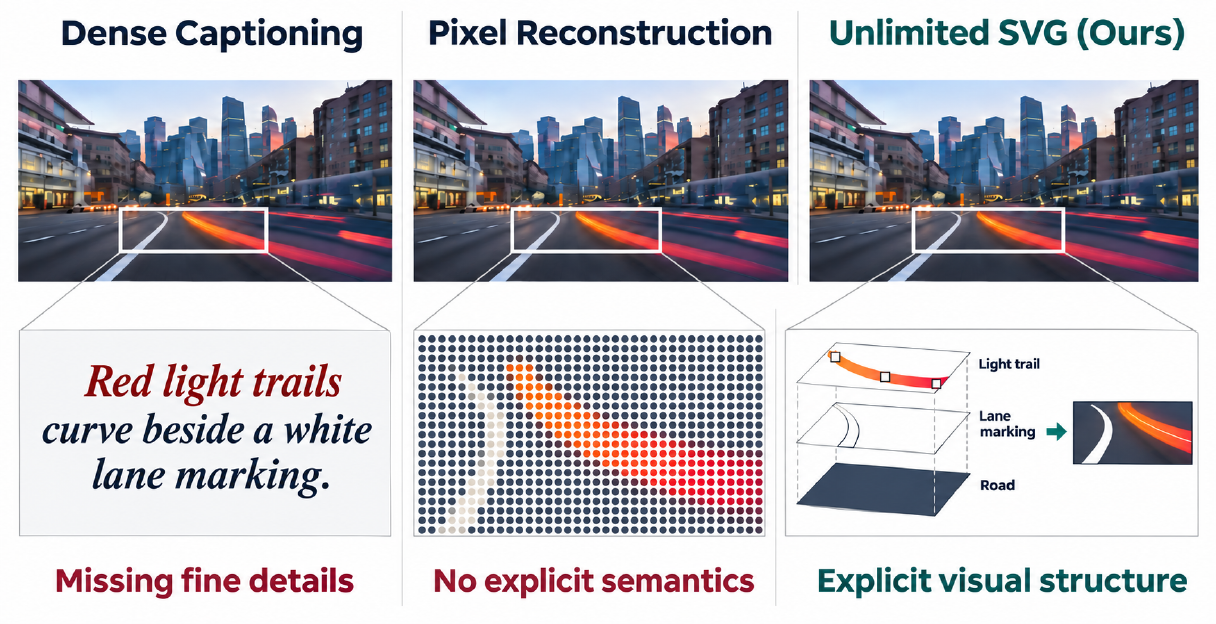}
  \caption{\textbf{Bridging visual fidelity and explicit graphical structure.} Dense captioning captures semantics but often misses fine-grained details, while pixel reconstruction preserves appearance but leaves graphical structure implicit. Unlimited SVG combines visual fidelity with explicit graphical structure through executable SVG programs.}
  \label{fig:overview}
\end{figure*}
\newpage

\section{Introduction}
To enable multimodal large language models to learn effectively from visual data, compressing high-dimensional images into compact representations has become a major research focus in recent years. Existing methods generally tackle this in two ways: describing images in natural language (such as dense captioning), or training models (such as auto-regressive and diffusion models) with generative tasks to reconstruct pixels. However, both approaches have limitations: natural-language descriptions often miss fine-grained visual details, while pixel reconstruction does not explicitly capture the graphical structure of an image, as illustrated in Fig.~\ref{fig:overview}.

Bridging this gap requires a representation that preserves fine-grained visual information while making its graphical organization explicit. Scalable Vector Graphics (SVG) offers such a representation: it retains geometric details and spatial layouts for faithful rendering, while encoding visual content through discrete, interpretable primitives, including shapes, attributes, and compositional layers, rather than raw pixels. These explicit graphical instructions make visual composition inspectable and executable, providing a structured representation that connects visual reconstruction with generation. Training models to reconstruct images as SVG thus enables structured visual generation while also providing fine-grained supervision for image understanding, offering a promising path toward unifying the two.

Motivated by this, we introduce Unlimited SVG, a framework that projects complex visual scenes into structured SVG representations. Specifically, it performs this projection via \emph{inverse rendering}, generating an executable SVG program whose rendered output matches the input image rather than predicting pixel tokens directly. 
This code-level constraint encourages the model to explicitly recover geometry, appearance, and layer composition. Since paired image-SVG data is scarce, we train Unlimited SVG through a quality-guided data flywheel built on \emph{Recursive Improvement}. 
In each iteration, the model synthesizes candidate SVGs for unlabeled Internet images, a rendering-based verifier scores their RGB similarity against the source image, and feedback learning updates the model with cross-entropy (CE) on positive samples and unlikelihood (UL) on negative ones. 
We further refine the model through reinforcement learning with RGB similarity and OCR-based rewards. 
Through this iterative inverse-rendering pipeline, Unlimited SVG develops two complementary capabilities: fine-grained visual perception, enabling accurate reconstruction of diverse visual details across dense scenes, and explicit visual logic, organizing these details into interpretable graphical primitives and compositional layers rather than an unstructured pixel representation.

Evaluating these capabilities requires going beyond existing SVG benchmarks, which primarily focus on relatively simple visual content and rely on aggregate similarity metrics that may overlook fine-grained reconstruction errors. To this end, we introduce Unlimited SVG Bench, which comprises 500 images across 15 visual categories and 22,796 image-specific evaluation questions. Through a roundtable of five multimodal models, the benchmark combines fine-grained visual assessment with perceptual and pixel-level similarity metrics to comprehensively evaluate complex image-to-SVG reconstruction.

Our contributions are summarized as follows:
\begin{itemize}
  \item \textbf{A compact yet powerful SVG model.}
  We introduce Unlimited SVG, a 3B MoE model with 0.5B active parameters, achieving 68.6 on Unlimited SVG Bench and outperforming Claude Opus 5.5 (46.6) and Qwen4 Max (45.8).
  \item \textbf{A quality-guided recursive improvement framework.} We build an iterative inverse-rendering data flywheel that pairs rendering-based verification with positive--negative feedback learning to scale training without manual annotations.
  \item \textbf{A comprehensive image-to-SVG benchmark.} We introduce Unlimited SVG Bench, a comprehensive benchmark covering 15 visual categories with 22,796 image-specific evaluation questions, to evaluate image-to-SVG projection across diverse visual domains.
\end{itemize}

\section{Related Work}
\subsection{Natural-Language Supervision for Visual Learning}
Natural language provides a compact, semantically meaningful interface for training models on visual data. Early dense-captioning work introduced the joint localization-and-description formulation, predicting multiple region captions rather than a single image-level sentence~\cite{johnson2016densecap}. Visual Genome broadened this setting with region descriptions plus object, attribute, and relationship annotations~\cite{krishna2017visualgenome}, making dense language supervision more explicitly grounded in scene structure. Localized Narratives further associates free-form descriptions with spatial traces over image regions~\cite{pont2020connecting}. More recently, CapRL applies reinforcement learning with verifiable rewards to open-ended image captioning: it defines caption utility by whether a vision-free language model can answer image questions from the generated caption alone~\cite{xing2026caprl}. This moves captioning beyond imitation of a single reference toward task-grounded semantic coverage. However, even dense or utility-optimized captions remain linguistic summaries: they typically omit exact contours, stroke widths, typography, texture, and drawing order. At larger scales, CLIP learns transferable visual representations through contrastive training on image--text pairs~\cite{radford2021learning}, and LLaVA uses visual instruction tuning to connect a vision encoder with a large language model~\cite{liu2023visual}. Thus, language supervision communicates what an image contains and can improve semantic coverage, but generally leaves much of its precise appearance and executable spatial structure implicit.

\subsection{Pixel Reconstruction for Visual Learning}
Generative objectives offer another route to learning from images by requiring models to reconstruct visual observations. Image GPT trains autoregressive Transformers to predict pixel sequences and demonstrates that this objective learns useful visual representations~\cite{chen2020generative}. Masked autoencoders instead reconstruct missing image patches, providing a scalable self-supervised objective for vision encoders~\cite{he2022masked}. Diffusion models learn image distributions through progressive denoising~\cite{ho2020denoising}, while latent diffusion reduces computational cost by operating in a compressed autoencoder space before decoding back to pixels~\cite{rombach2022highresolution}. These methods preserve appearance and can learn strong semantic features, but their reconstruction targets remain pixels or learned latent variables. Object identities, geometric primitives, and compositional relationships are not explicitly specified by the target representation. This motivates a complementary training space in which visual predictions are expressed as interpretable graphical instructions and can be checked through rendering.

\subsection{Image-to-SVG and Structured Visual Generation}
SVG represents visual content through explicit shapes, paths, text, transformations, and drawing order~\cite{svg11}. Traditional raster-to-vector tools such as VTracer use region clustering, boundary tracing, and curve fitting to produce compact color vector graphics, with stacked or cutout arrangements~\cite{vtracer}. This is an effective approach to appearance-based vectorization, but its geometric regions do not inherently identify semantic objects, and lettering is traced as shapes rather than transcribed into editable text. Differentiable rasterization in DiffVG enables optimization of vector parameters using image-space losses~\cite{li2020diffvg}; LIVE promotes layer-wise topology through progressive path optimization~\cite{ma2022live}; and LayerPeeler uses vision-language and diffusion models to recover layered structures through iterative peeling~\cite{wu2025layerpeeler}. Learning-based generation also progresses from DeepSVG's hierarchical shape and command representations~\cite{carlier2020deepsvg} to StarVector's direct multimodal SVG code generation~\cite{rodriguez2025starvector} and OmniSVG's discrete parameterization of commands and coordinates~\cite{yang2025omnisvg}. Complementary text-to-SVG methods, including VectorFusion and SVGDreamer, distill image diffusion priors into vector graphics~\cite{jain2023vectorfusion,xing2024svgdreamer}. Building on these developments, Unlimited SVG targets image-conditioned reconstruction of diverse, complex scenes using a compact model derived from DeepSeek-OCR~\cite{wei2025deepseek}. Compared with VTracer's tracing pipeline, it learns to generate graphical instructions from visual context, including geometric primitives and text. Its reconstruction target combines fine-grained appearance with explicit geometry and graphical composition, providing a structured interface between visual perception and generation. By expressing visual content as executable graphical instructions, SVG makes geometric and compositional decisions inspectable.

\section{Unlimited SVG}
\label{sec:svg_model}
As illustrated in Fig.~\ref{fig:overview}, Unlimited SVG builds on DeepSeek-OCR~\cite{wei2025deepseek}, pairing its DeepEncoder visual encoder with a 3B Mixture-of-Experts (MoE) decoder. Specifically, DeepEncoder compresses a $2048\times2048$ global image into 1024 visual tokens to preserve context capacity, while the MoE decoder generates SVG code autoregressively with approximately 0.5B active parameters per token—enabling efficient synthesis of long SVG outputs.

\subsection{Inverse Rendering}
We formulate image-to-SVG projection as \emph{inverse rendering}: conditioned solely on the encoded input image, the model autoregressively synthesizes an executable SVG program specifying shapes, appearance attributes, text, and layer composition. To complete the inverse-rendering loop, we extract the generated \texttt{<svg>...\allowbreak</svg>} document, parse it as XML, and render it back into pixel space for direct comparison against the input image. Unlike source-string matching alone, this execution-based verification directly exposes visual discrepancies—such as missing text, displaced contours, and incorrect layer overlap—that code-level inspection may miss.

\subsection{Training}
\label{sec:svg_training}
Our training pipeline consists of three successive stages: autoregressive pretraining, quality-guided post-training with positive and negative feedback, and reinforcement learning for SVG reconstruction. The first stage establishes image-conditioned SVG generation, the second reinforces preferred generations and suppresses dispreferred ones through cross-entropy and unlikelihood objectives, and the third directly optimizes rendered reconstruction quality using visual and OCR-based rewards.

\begin{figure*}[t]
    \centering
    \includegraphics[width=\textwidth]{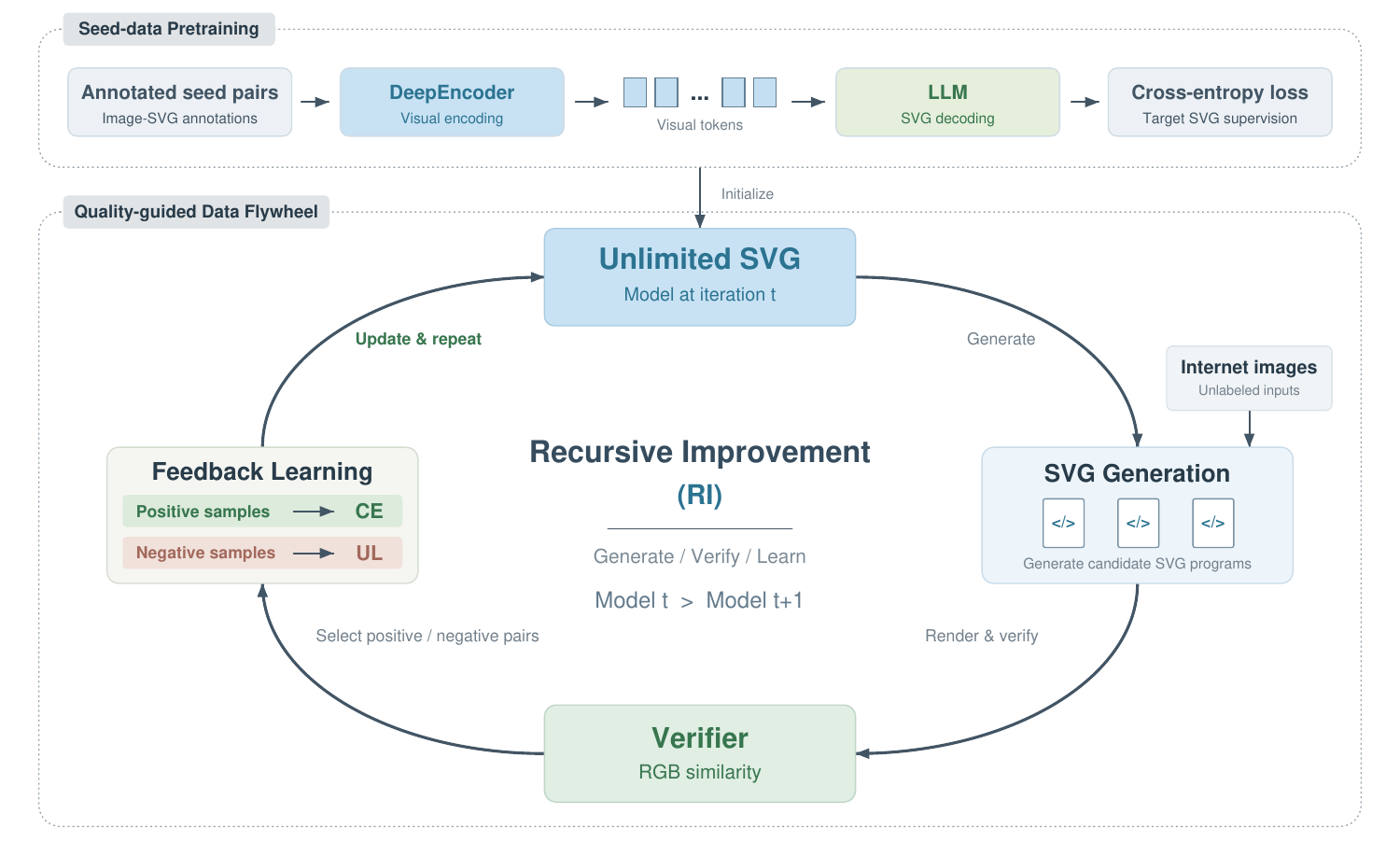}
    \caption{Overview of the Recursive Improvement (RI) data
    flywheel. Annotated image--SVG pairs initialize the model
    through cross-entropy pretraining. The model then generates
    SVG candidates from internet images. A verifier evaluates
    their rendered outputs using RGB similarity and selects
    positive and negative samples for cross-entropy and
    unlikelihood training, respectively. The updated model
    generates candidates for the next round.}
    \label{fig:data-flywheel}
\end{figure*}

\subsection{Data Flywheel}
\label{sec:svg_data_flywheel}
We first annotate a seed batch of image--SVG pairs using Internet-sourced data. This initial dataset is used to train the model with cross-entropy, providing the starting point for an iterative data flywheel. In each subsequent round $r$, the current model generates candidate SVG programs for reference images. We render each candidate and compare its RGB pixels with the source image, obtaining a reconstruction similarity score: 
\begin{equation}
  q_i^{(r)}=\operatorname{Sim}_{\mathrm{RGB}}
  \left(I_i,\mathcal{R}(S_i^{(r)})\right).
  \label{eq:svg_data_similarity}
\end{equation}
Based on their reconstruction similarity, generated SVGs are divided into positive and negative examples. High-quality reconstructions serve as positive examples for cross-entropy training, while low-quality reconstructions provide negative examples for unlikelihood training.

We denote each supervised training set by $\mathcal{D}_{\mathrm{pre}}=\{(I_i,p_i,S_i^\star)\}$, where $S_i^\star$ is an annotated seed target or a retained model-generated SVG. After the initial training on annotated data, we train the model on the filtered data and use the updated model to generate candidates for the next screening round. Repeating \emph{generation, rendering, RGB-similarity filtering, and training} closes the loop between model development and data construction, with the aim of progressively improving the supervision available for image-to-SVG learning.

\subsection{Autoregressive Pretraining}
Pretraining minimizes cross-entropy over the supervised SVG continuation. For a target program $S^\star$ of length $T$, the objective is
\begin{equation}
  \mathcal{L}_{\mathrm{pre}}(\theta)
  =-\mathbb{E}_{(I,p,S^\star)\sim\mathcal{D}_{\mathrm{pre}}}
  \left[\frac{1}{T}\sum_{t=1}^{T}
  \log P_\theta(s_t^\star\mid E(I),p,s_{<t}^\star)\right].
  \label{eq:svg_pretraining}
\end{equation}
Teacher forcing supplies the preceding target tokens when predicting each next token. The released model implements shifted next-token cross-entropy when target labels are supplied. Unlike pixel reconstruction, this objective supervises an executable sequence of graphical decisions, so errors in coordinates, attributes, or text correspond to explicit changes in the generated representation.

\subsection{Unlikelihood Post-Training with Positive and Negative Examples}
Starting from the pretrained model, we collect generated SVG outputs and organize them into positive and negative examples. Let $\mathcal{D}_{+}$ and $\mathcal{D}_{-}$ denote the corresponding sets. Positive examples provide preferred continuations to reinforce, while negative examples identify continuations whose probability should be reduced. This follows the motivation of unlikelihood training, which augments likelihood learning with a penalty on undesirable generations~\cite{welleck2020unlikelihood}.

\Needspace{7\baselineskip}
For a negative example $S^-=(s_1^-,\ldots,s_{T^-}^-)$, let
$q_t^-=P_\theta(s_t^-\mid E(I),p,s_{<t}^-)$
be the model's probability for its target token. We use the standard unlikelihood penalty
\begin{equation}
  \mathcal{L}_{\mathrm{UL}}(\theta)
  =-\mathbb{E}_{(I,p,S^-)\sim\mathcal{D}_{-}}
  \left[\frac{1}{T^-}\sum_{t=1}^{T^-}
  \log(1-q_t^-)\right].
  \label{eq:svg_unlikelihood}
\end{equation}
The post-training objective combines maximum likelihood on positive examples with unlikelihood on negative examples,
\begin{equation}
  \mathcal{L}_{\mathrm{post}}(\theta)
  =\mathcal{L}_{+}(\theta)
  +\lambda\mathcal{L}_{\mathrm{UL}}(\theta),
  \qquad\lambda\geq0,
  \label{eq:svg_posttraining}
\end{equation}
where $\mathcal{L}_{+}$ has the same cross-entropy form as Equation~\ref{eq:svg_pretraining}, evaluated on $\mathcal{D}_{+}$, and $\lambda$ controls the relative contribution of negative-example suppression. Minimizing $\mathcal{L}_{\mathrm{UL}}$ reduces the probabilities of negatively supervised targets, while $\mathcal{L}_{+}$ reinforces preferred SVG continuations. This stage supplies explicit positive and negative feedback about the model's generated programs after pretraining.

\subsection{Reinforcement Learning for SVG Reconstruction}
\label{sec:svg_ppo}
Starting from the model refined by CE/UL feedback learning, we apply Proximal Policy Optimization (PPO)~\cite{schulman2017ppo} to directly optimize the quality of its rendered reconstructions. We view the same autoregressive model $P_\theta$ as a policy $\pi_\theta$. For an input image $I$, this policy samples an SVG program $S$, which is rendered to obtain $\hat{I}=\mathcal{R}(S)$. The RGB similarity used for sample selection in the flywheel now provides a reward for policy optimization. We complement it with an OCR-based reward to give explicit feedback on reconstructed text, whose small image regions may contribute relatively little to the overall RGB score. The combined reward is
\begin{equation}
  r(I,S)=w_{\mathrm{RGB}}\operatorname{Sim}_{\mathrm{RGB}}(I,\hat{I})
  +w_{\mathrm{OCR}}\operatorname{Score}_{\mathrm{OCR}}(I,\hat{I}),
  \qquad w_{\mathrm{RGB}},w_{\mathrm{OCR}}\geq0,
  \label{eq:svg_ppo_reward}
\end{equation}
where $w_{\mathrm{RGB}}$ and $w_{\mathrm{OCR}}$ control the relative contributions of visual and textual fidelity. Both terms evaluate the rendered reconstruction against the source image: RGB similarity supplies feedback on overall appearance, while the OCR score emphasizes readable, faithful text. These numerical scores provide graded feedback on sampled outputs, complementing the positive--negative supervision of the preceding stage.

Let $h_t=(E(I),p,s_{<t})$ be the generation context at step $t$. PPO collects programs using a fixed behavior policy $\pi_{\theta_{\mathrm{old}}}$ and updates the policy through the token-level probability ratio
\begin{equation}
  \rho_t(\theta)=
  \frac{\pi_\theta(s_t\mid h_t)}
       {\pi_{\theta_{\mathrm{old}}}(s_t\mid h_t)}.
  \label{eq:svg_ppo_ratio}
\end{equation}
With advantage estimates $\hat{A}_t$ derived from the reconstruction reward and a learned value baseline, define $\bar{\rho}_t(\theta)=\operatorname{clip}(\rho_t(\theta),1-\epsilon,1+\epsilon)$. The clipped policy objective is
\begin{equation}
  \mathcal{J}_{\mathrm{PPO}}(\theta)=
  \mathbb{E}_{\mathrm{old}}
  \left[\frac{1}{T}\sum_{t=1}^{T}
  \min\!\left(
    \rho_t(\theta)\hat{A}_t,
    \bar{\rho}_t(\theta)\hat{A}_t
  \right)\right],
  \label{eq:svg_ppo_objective}
\end{equation}
where $\mathbb{E}_{\mathrm{old}}$ averages over training images and programs sampled from the behavior policy, $T$ is the program length, and $\epsilon>0$ is the clipping parameter. Maximizing this objective improves expected reconstruction reward while limiting the incentive for large changes to sampled-token probabilities. The value model is trained to predict returns from the combined reward. Because both reward components are computed after SVG execution, PPO can optimize rendered appearance and text fidelity without differentiating through the renderer or OCR system.

\section{Unlimited SVG Bench}
\label{sec:unlimited_svg_bench}

Existing SVG generation benchmarks mostly focus on icons, simple illustrations, or controlled vector graphics and evaluate outputs via aggregate similarity metrics or learned quality scorers~\cite{svgauge,svgscore,svgeval,yang2025omnisvg}. However, these metrics cannot pinpoint specific reconstruction errors on complex natural images. Building detailed rubrics for every image is also challenging, as a single multimodal model can introduce individual biases, while manual annotation is costly and hard to scale.

To address these limitations, we introduce Unlimited SVG Bench, which pairs 500 images with 22,796 image-specific yes/no questions. To mitigate individual model biases, we bring together five general multimodal models in an evaluation roundtable to jointly construct rubrics and assess SVG reconstructions.

\subsection{Task and Dataset}
\label{sec:svg_task_data}

Unlimited SVG Bench evaluates the ability to reconstruct a reference image as SVG. Given an image of width $W$ and height $H$, a model produces an SVG that is rendered on a fixed $W \times H$ canvas. Evaluation is based on the visual agreement between the rendered output and the reference image. The evaluation questions are not provided to models during generation.
All general multimodal baselines are evaluated in a single inference pass per image, without tools or an additional system prompt, with reasoning settings and sampling temperature following each provider's defaults; Unlimited SVG takes only the reference image as input without a text prompt. Generated outputs undergo automated validity checks and are rendered using resvg under a fixed font configuration.

\begin{figure}[t]
    \centering
    \includegraphics[width=\linewidth]{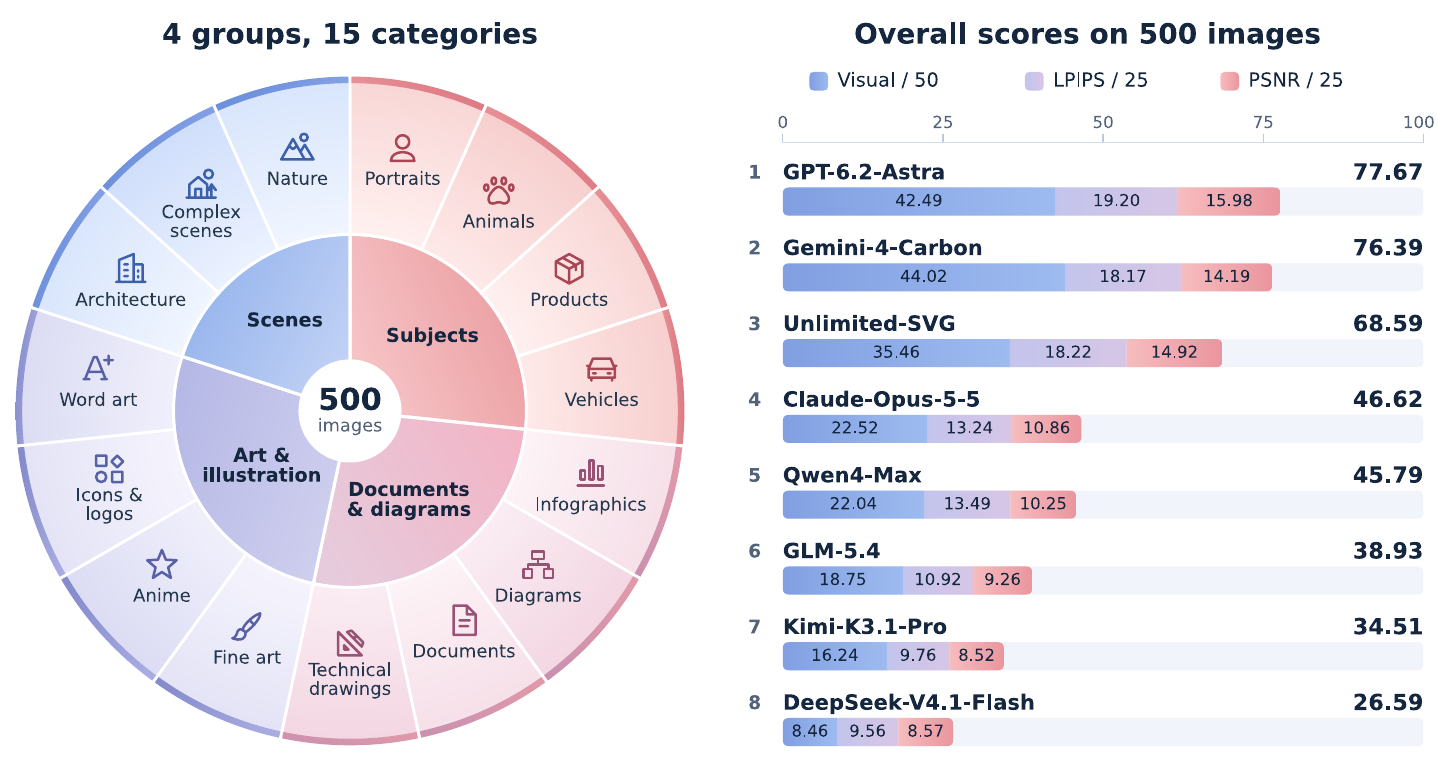}
    \caption{Overview of Unlimited SVG Bench. The left panel shows the four groups and 15 categories covering all 500 images. The right panel ranks eight models by overall score and shows the contributions of visual evaluation (50 points), LPIPS (25 points), and PSNR (25 points).}
    \label{fig:svg_bench_data}
\end{figure}

We manually verified and categorized all 425 real and 75 generated images across 15 categories (Fig.~\ref{fig:svg_bench_data}). Each image is paired with 3 to 90 scored yes/no questions (45.6 on average) covering five visual dimensions: attributes, actions, layout, scenes, and relations.

\subsection{Roundtable Rubric Construction}
\label{sec:svg_rubric_construction}

The evaluation roundtable consists of five general multimodal models, namely GPT-6.2 Astra~\cite{openai2026astra}, Gemini 4 Carbon~\cite{kavukcuoglu2026carbon}, Claude Opus 5.5~\cite{anthropic2026opus55}, Qwen4 Max~\cite{alibaba2026qwen4max}, and DeepSeek V4.1 Flash~\cite{deepseek2026flash}. Membership is determined by reliable completion of question generation and judging tasks. All five models also participate as SVG generation baselines.

Each roundtable model independently examines the reference image and produces a proposal containing dimension weights and yes/no questions. For each of the five evaluation dimensions, the model assigns an integer weight from 0 to 3. A weight of 0 indicates that the dimension is not applicable to the image. Each question belongs to one dimension and specifies a visual fact to be checked.

For each image, one roundtable model consolidates the five proposals into a final question set. The consolidator rotates among roundtable members according to image order, and proposer identities are withheld during consolidation. 

Dimension weights are aggregated separately from question consolidation. For a given image, let $a_{r,d}$ denote the weight assigned to dimension $d$ by proposer $r$. The aggregated dimension weight is
\begin{equation}
    W_d = \frac{1}{5}\sum_{r\in\mathcal{M}} a_{r,d}.
    \label{eq:svg_dimension_weight}
\end{equation}
The consolidator does not modify these weights. The resulting question set and dimension weights define a rubric for each image shared by all evaluated models.

\subsection{Roundtable Evaluation and Scoring}
\label{sec:svg_evaluation_scoring}

Each valid output is blindly evaluated by non-generator roundtable models, yielding four judges for roundtable members and five for external models. Under a conservative factual protocol, judges mark each question \texttt{true} only when the output clearly satisfies the specified visual target. Question pass rates are aggregated into a rubric visual score $P_m \in [0, 100]$ using frozen dimension weights and difficulty factors estimated solely from the five roundtable models.

To complement rubric checks with direct visual fidelity, we incorporate perceptual similarity via LPIPS \cite{zhang2018perceptual} and pixel agreement via PSNR computed from RGB MSE on standardized renders. Each metric is mapped to ten discrete levels using fixed absolute thresholds, yielding an LPIPS score $s^{\mathrm{LPIPS}}_m \in [0, 25]$ and a PSNR score $s^{\mathrm{PSNR}}_m \in [0, 25]$. The combined score for a valid output is
\begin{equation}
    s_m = 0.50 P_m + s^{\mathrm{LPIPS}}_m + s^{\mathrm{PSNR}}_m,
    \label{eq:svg_combined_score}
\end{equation}
while outputs failing validity checks receive $s_m = 0$. The final benchmark score is the mean of $s_m$ across all 500 images. Because all test images, rubrics, weights, and thresholds are frozen before evaluation, adding new models never alters existing scores. Complete judging rules, weighting equations, image preprocessing, and discretization thresholds are detailed in Appendix~\ref{app:svg_bench_scoring}.

\subsection{Benchmark Results}
\label{sec:svg_bench_results}

Table~\ref{tab:svg_bench_results} reports the results of Unlimited SVG and seven general multimodal baselines on Unlimited SVG Bench. The LPIPS and PSNR columns denote the mean score contributions of $s^{\mathrm{LPIPS}}$ (out of 25) and $s^{\mathrm{PSNR}}$ (out of 25), respectively.

\begin{table}[!htbp]
    \centering
    \small
    \setlength{\tabcolsep}{2.2pt}
    \renewcommand{\arraystretch}{1.15}
    \caption{Results of Unlimited SVG and seven general multimodal baselines on Unlimited SVG Bench. Higher values indicate better performance. Bold numerical values denote the highest reported point estimate in each metric.}
    \label{tab:svg_bench_results}
    \begin{tabular}{@{}lccrrrrrrrr@{}}
        \toprule
        \multirow{2}{*}{Model} & \multirow{2}{*}{Role} & \multirow{2}{*}{\shortstack{Overall\\score}} & \multirow{2}{*}{\shortstack{Visual $P$\\(/100)}} & \multicolumn{2}{c}{Similarity pts} & \multicolumn{5}{c}{Visual dimensions} \\
        \cmidrule(lr){5-6}\cmidrule(lr){7-11}
        & & & & \shortstack{LPIPS\\(/25)} & \shortstack{PSNR\\(/25)} & Attr. & Action & Layout & Scene & Rel. \\
        \midrule
        GPT-6.2 Astra & R & \shortstack{\textbf{77.7}\\{\scriptsize[76.6, 78.7]}} & 85.0 & \textbf{19.2} & \textbf{16.0} & 79.2 & 89.0 & \textbf{93.4} & 79.8 & 85.7 \\
        Gemini 4 Carbon & R & \shortstack{76.4\\{\scriptsize[75.5, 77.3]}} & \textbf{88.0} & 18.2 & 14.2 & \textbf{84.4} & \textbf{90.1} & 92.8 & \textbf{84.2} & \textbf{89.7} \\
        \textbf{Unlimited SVG} & Ours & \shortstack{68.6\\{\scriptsize[67.5, 69.7]}} & 70.9 & 18.2 & 14.9 & 60.8 & 74.3 & 87.0 & 66.4 & 67.5 \\
        Claude Opus 5.5 & R & \shortstack{46.6\\{\scriptsize[45.0, 48.2]}} & 45.0 & 13.2 & 10.9 & 30.8 & 42.4 & 72.7 & 29.5 & 47.6 \\
        Qwen4 Max & R & \shortstack{45.8\\{\scriptsize[44.2, 47.4]}} & 44.1 & 13.5 & 10.2 & 32.9 & 42.4 & 72.2 & 26.3 & 43.1 \\
        GLM-5.4 & E & \shortstack{38.9\\{\scriptsize[37.3, 40.6]}} & 37.5 & 10.9 & 9.3 & 29.5 & 37.0 & 47.6 & 28.5 & 41.8 \\
        Kimi K3.1 Pro & E & \shortstack{34.5\\{\scriptsize[33.2, 35.8]}} & 32.5 & 9.8 & 8.5 & 25.5 & 31.9 & 41.6 & 26.2 & 36.0 \\
        DeepSeek V4.1 Flash & R & \shortstack{26.6\\{\scriptsize[25.7, 27.6]}} & 16.9 & 9.6 & 8.6 & 13.2 & 16.4 & 20.3 & 17.2 & 18.9 \\
        \bottomrule
    \end{tabular}
    \par\vspace{4pt}
    \begin{minipage}{\linewidth}
        \scriptsize
        R denotes a roundtable member, E an external baseline, and Ours our model. Unlimited SVG is evaluated by all five roundtable members. Visual $P$ is on a 0 to 100 scale and weighted by 0.50 in the overall score; LPIPS and PSNR report the mean score contributions $s^{\mathrm{LPIPS}}$ (max 25) and $s^{\mathrm{PSNR}}$ (max 25), respectively. Brackets show 95\% bootstrap confidence intervals over the 500 test images (5,000 resamples). Attr.\ and Rel.\ denote attributes and relations, respectively.
    \end{minipage}
\end{table}

Unlimited SVG ranks third with an overall score of 68.6, exceeding Claude Opus 5.5 and Qwen4 Max by 22.0 and 22.8 points, respectively. It also ranks third in the rubric visual score and in all five visual dimensions, and ranks second in both LPIPS and PSNR contributions.

\section{Unlocking the Perceptual Potential of VLMs}
\subsection{Fine-Grained Visual Perception}
Unlike coarse captions that describe only salient objects, SVG synthesis requires the model to explicitly specify geometric primitives, coordinates, and appearance attributes. This provides a more fine-grained reconstruction target, making visual discrepancies in small features, object boundaries, and relative spatial positions directly observable in the rendered output. Consequently, SVG synthesis offers a promising form of structured visual supervision that goes beyond coarse natural-language descriptions.

A key advantage of this formulation is that generated SVG annotations can be rendered and automatically filtered by reconstruction quality, supplying dense geometric supervision beyond what natural-language descriptions typically capture. The effectiveness of such supervision will depend on reconstruction fidelity, domain diversity, and the handling of uncertain or omitted visual details. While our current evaluation focuses on image-to-SVG reconstruction rather than downstream pretraining gains, these results highlight the promise of SVG synthesis as a scalable perceptual signal for future VLMs.

\subsection{Connecting Understanding and Generation}
In image-to-SVG synthesis, visual perception and graphical composition are tightly coupled: the model must identify visible elements, estimate their geometric properties, and organize them into executable drawing instructions. Every predicted contour, attribute, and spatial arrangement directly affects the rendered output. This makes SVG a unified representation for visual reconstruction, explicit graphical composition, and element-level editing, while exposing intermediate graphical decisions for inspection.

Nevertheless, explicit visual logic should be distinguished from full semantic understanding. A model may produce a visually accurate SVG without recovering the correct semantic identities, part-whole relationships, or hierarchical organization of the depicted objects, since multiple structurally different programs can render to nearly identical images. Therefore, rendering fidelity alone is insufficient to establish semantic comprehension. Evaluating deeper visual understanding requires complementary tests of object recognition, semantic grouping, relational reasoning, and consistency under targeted edits.

\subsection{Toward Embodied Settings}
Fine-grained visual representations also hold promise for supporting embodied agents. A renderable scene abstraction can make an agent's internal estimates of object positions and part-whole relationships explicit prior to action execution, potentially aiding spatial planning and rendering its geometric assumptions transparent and inspectable.

\section{Conclusion}
We presented Unlimited SVG, a 3B Mixture-of-Experts model with approximately 0.5B active parameters per token that projects complex visual scenes into structured, renderable SVG programs via inverse rendering. Through a quality-guided Recursive Improvement data flywheel, the model develops two complementary capabilities: fine-grained visual perception for detail reconstruction and explicit visual logic for organizing details into interpretable graphical primitives and compositional layers. On Unlimited SVG Bench, Unlimited SVG scores 68.6, outperforming Claude Opus 5.5 (46.6) and Qwen4 Max (45.8), demonstrating effective image-to-SVG reconstruction at a compact active-parameter scale. By making visual content explicit, executable, and inspectable, Unlimited SVG offers a promising direction for structured visual generation and scalable graphical supervision. We hope that Unlimited SVG and Unlimited SVG Bench will inspire further research on structured visual coding, unified multimodal generation and understanding, and fine-grained visual representations for embodied agents.

\bibliography{main}

\appendix

\section{Details of Roundtable Evaluation and Scoring}
\label{app:svg_bench_scoring}

This section specifies the judging protocol, question weighting formulation, image preprocessing, and similarity discretization used in Unlimited SVG Bench (Section~\ref{sec:svg_evaluation_scoring}).

\subsection{Judging Protocol}

Each valid output is independently evaluated by the roundtable models, excluding the model that generated it. An output from a roundtable member therefore receives four evaluations, while an output from an external model receives five. Judges are given the reference image, the rendered output, gridded versions of both images, and the complete question set. Generator identities and question weights are withheld.

For each question, judges return either \texttt{true} or \texttt{false} based on the visible content of the images. The judging instructions adopt a conservative rule in which the default answer is \texttt{false}; a question is marked \texttt{true} only when the rendered output clearly satisfies its specified target. Approximate matches, partial matches, and simplifications that omit required details are marked \texttt{false}. Counts must match exactly, and text is checked character by character in the rendered image. For position and size, a discrepancy of 0.05 or more in normalized coordinates or dimensions is marked \texttt{false}. Flat vector rendering is acceptable, but does not excuse missing visual details.

\subsection{Rubric Visual Score}

The following definitions apply independently to each image, and we omit the image index for clarity. Let $\mathcal{J}_m = \mathcal{M}\setminus\{m\}$ denote the judges assigned to model $m$. This set contains four members when $m\in\mathcal{M}$ and all five members otherwise. Let $y_{j,m,q}\in\{0,1\}$ denote judge $j$'s decision on question $q$ for model $m$. The pass rate for question $q$ is
\begin{equation}
    v_{m,q}
    =
    \frac{1}{|\mathcal{J}_m|}
    \sum_{j\in\mathcal{J}_m} y_{j,m,q}.
    \label{eq:svg_question_pass_rate}
\end{equation}

We estimate question difficulty using only the outputs of the five roundtable models. For question $q$, the mean pass rate and difficulty factor are
\begin{equation}
    p_q = \frac{1}{5}\sum_{m\in\mathcal{M}} v_{m,q},
    \qquad
    f_q = 1.5-p_q.
    \label{eq:svg_question_difficulty}
\end{equation}
Unlimited SVG and other external models are excluded from this estimation. Since $p_q\in[0,1]$, the difficulty factor lies in $[0.5,1.5]$.

Before normalizing question weights, we scale each dimension by a coefficient that reflects its difficulty for the roundtable models, so that dimensions on which the roundtable succeeds more often contribute less. Let $\bar{p}_d$ be the mean pass rate of all questions of dimension $d$ across the 500 images, computed from the five roundtable outputs. The effective dimension weight is
\begin{equation}
    \widetilde{W}_d = \alpha_d W_d,
    \qquad
    \alpha_d = \frac{1.5-\bar{p}_d}{\max_{d'}(1.5-\bar{p}_{d'})}.
    \label{eq:svg_effective_dimension_weight}
\end{equation}
The resulting coefficients are 1.000 for scenes, 0.979 for attributes, 0.897 for actions, 0.880 for relations, and 0.736 for layout.

Two kinds of questions are excluded from scoring. A question is excluded when all five roundtable outputs receive the same pass rate, since it does not distinguish the roundtable models, and when the correlation between its pass rates on the five roundtable outputs and the mean pass rate of those outputs on the same image is negative. Let $Q_d$ be the set of remaining questions assigned to dimension $d$, and let $d(q)$ denote the dimension of question $q$. Its normalized weight is
\begin{equation}
    w_q =
    \frac{\widetilde{W}_{d(q)}}
         {\sum_{d'}\widetilde{W}_{d'}}
    \cdot
    \frac{f_q}
         {\sum_{q'\in Q_{d(q)}} f_{q'}}.
    \label{eq:svg_question_weight}
\end{equation}
The effective dimension weights determine the total contribution of each dimension, while the difficulty factors redistribute weight among questions within that dimension. For dimensions with positive effective weight, every retained question receives positive weight.

Let $Q$ denote the complete question set for the image. The rubric visual score of model $m$ is
\begin{equation}
    P_m = 100\sum_{q\in Q} w_q v_{m,q}.
    \label{eq:svg_visual_score}
\end{equation}

\subsection{Similarity Metrics and Score Aggregation}

To complement rubric checks with direct visual fidelity, we compute LPIPS for perceptual and structural similarity alongside PSNR derived from RGB MSE for pixel and color fidelity. Both the reference image and the rendered output are composited onto a white background and resized with Lanczos resampling so that the longer side of the reference image equals 256 pixels (preserving aspect ratio with white padding, and clamping each side to at least 64 pixels).

For perceptual similarity, we compute the LPIPS distance $\ell_m$ using AlexNet and convert it to a similarity score
\begin{equation}
    S_m = 100e^{-\ell_m},
    \label{eq:svg_perceptual_similarity}
\end{equation}
which is mapped to one of ten discrete levels $g^{\mathrm{LPIPS}}_m \in \{0, 1, \dots, 9\}$ using nine fixed thresholds from 50 to 90 in steps of 5,
\begin{equation}
    g^{\mathrm{LPIPS}}_m = \sum_{t \in \{50, 55, \dots, 90\}} \mathbb{I}\!\left[S_m \ge t\right],
    \qquad
    s^{\mathrm{LPIPS}}_m = \frac{25}{9}g^{\mathrm{LPIPS}}_m.
    \label{eq:svg_perceptual_level}
\end{equation}

For RGB agreement, we compute the mean squared error $\mathrm{MSE}_m$ over normalized RGB values in $[0, 1]$ across all pixels and channels, convert it to peak signal-to-noise ratio
\begin{equation}
    \mathrm{PSNR}_m = -10\log_{10}(\mathrm{MSE}_m),
    \label{eq:svg_psnr}
\end{equation}
(with $\mathrm{PSNR}_m = +\infty$ when $\mathrm{MSE}_m = 0$), and map it to one of ten discrete levels $g^{\mathrm{PSNR}}_m \in \{0, 1, \dots, 9\}$ using nine fixed thresholds from 8 to 24\,dB in steps of 2\,dB,
\begin{equation}
    g^{\mathrm{PSNR}}_m = \sum_{t \in \{8, 10, \dots, 24\}} \mathbb{I}\!\left[\mathrm{PSNR}_m \ge t\right],
    \qquad
    s^{\mathrm{PSNR}}_m = \frac{25}{9}g^{\mathrm{PSNR}}_m.
    \label{eq:svg_psnr_level}
\end{equation}
Discretizing both metrics into ten tiers preserves fine discrimination while preventing extreme outliers from skewing the dataset average. Both sets of thresholds are absolute and fixed independently of the evaluated models, so adding new models does not alter the scores of existing ones.

Combining the rubric visual score and both similarity components gives Eq.~\eqref{eq:svg_combined_score}, where the rubric visual component contributes up to 50 points, LPIPS contributes up to 25 points ($\frac{25}{9}$ points per tier), and PSNR contributes up to 25 points ($\frac{25}{9}$ points per tier). Outputs that fail validity checks receive $s_m = 0$. Restoring the image index, the final benchmark score is
\begin{equation}
    \mathrm{Score}(m)
    =
    \frac{1}{500}\sum_{i=1}^{500} s_{i,m}.
    \label{eq:svg_benchmark_score}
\end{equation}

The test images and question sets are fixed before evaluation. Question weights are estimated from the roundtable outputs and subsequently frozen. Additional models are evaluated using the same images, questions, weights, and similarity thresholds, with all five roundtable members serving as judges. Adding a model does not trigger question reconstruction or weight recalibration. The benchmark images, question sets, scoring configuration, and baseline results are released together.

\section{Qualitative Comparisons on Unlimited SVG Bench}
\label{app:svg_bench_cases}

Each row pairs a reference image (left) with the rendered SVGs produced by the evaluated models. The number below each rendering is its score out of 100, computed as described in Appendix~\ref{app:svg_bench_scoring}.

\noindent\begin{minipage}{\linewidth}
    \captionsetup{type=figure}
    \centering
    \includegraphics[width=\linewidth]{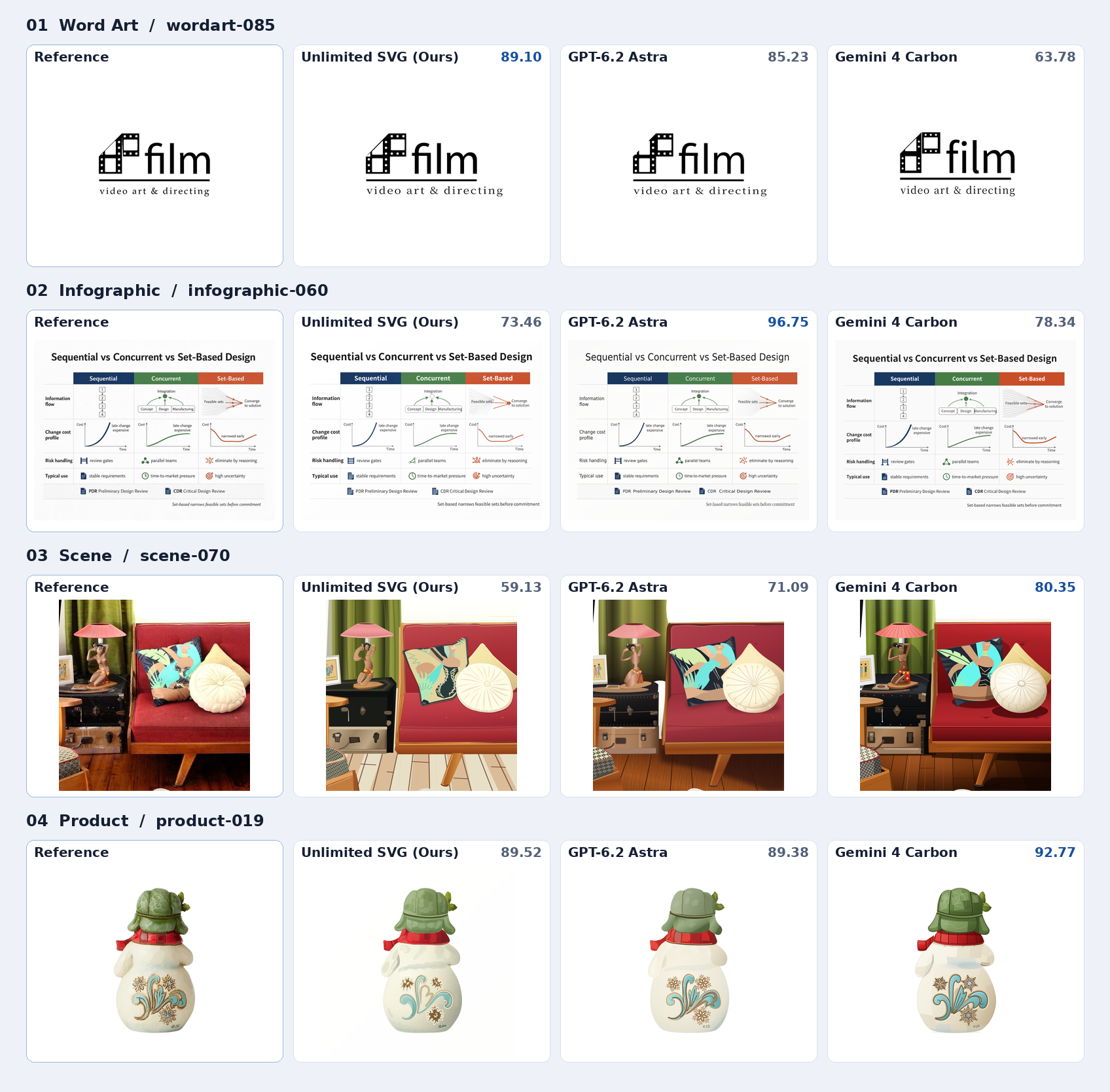}
    \caption{Unlimited SVG (Ours), GPT-6.2 Astra, and Gemini 4 Carbon reconstruct a film logo, a design infographic, a living room, and a snowman figurine, in row order.}
    \label{fig:svg_bench_cases_1}
\end{minipage}

\newpage
\noindent\begin{minipage}{\linewidth}
    \captionsetup{type=figure}
    \centering
    \includegraphics[width=\linewidth]{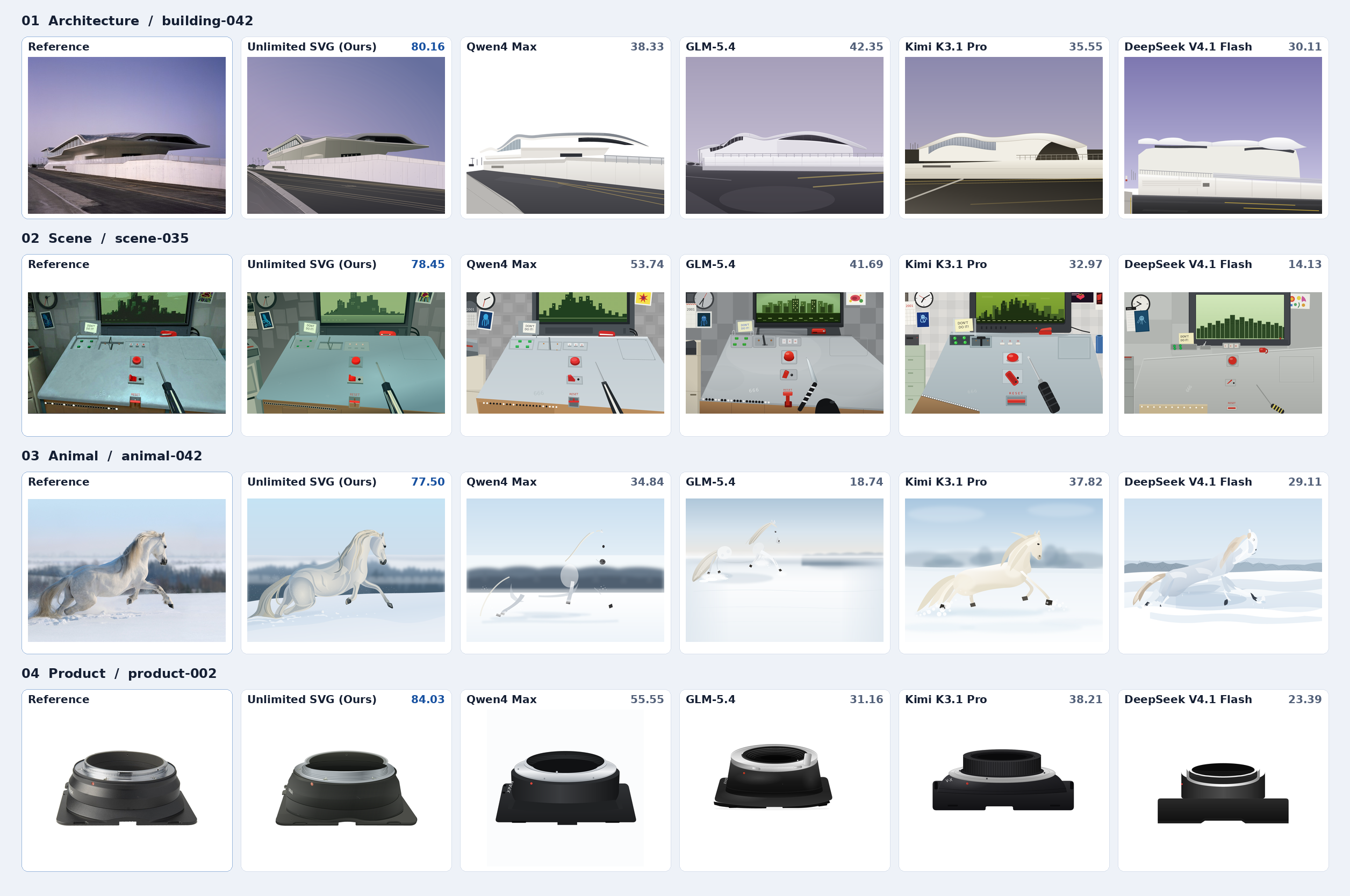}
    \caption{Unlimited SVG (Ours), Qwen4 Max, GLM-5.4, Kimi K3.1 Pro, and DeepSeek V4.1 Flash reconstruct a building with a curved roof, a control console, a white horse in the snow, and a camera lens adapter, in row order.}
    \label{fig:svg_bench_cases_2}
\end{minipage}

\end{document}